\documentclass{article}
\usepackage{graphicx} 
\usepackage{comment}
\usepackage[a4paper,margin=2.5cm]{geometry}
\usepackage{blindtext}
\usepackage{hyperref}

\usepackage[shortlabels]{enumitem}
\usepackage{amsmath, amssymb, mathabx, comment, mathrsfs}
\usepackage{graphicx}
\usepackage{subcaption}
\usepackage{array, multirow}
\usepackage[font=small,labelfont=bf]{caption} 
\usepackage{lipsum}
\usepackage{amsfonts}
\usepackage{amssymb}
\usepackage{tabularx}
\usepackage{booktabs}
\usepackage{graphicx}
\usepackage{epstopdf}
\usepackage{algorithmic}
\usepackage{mathtools}
\usepackage{tikz}
\usepackage{todonotes}
\usepackage{float}
\usepackage{amsthm}

\RequirePackage{epsfig}
\RequirePackage{amssymb}
\RequirePackage{natbib}
\RequirePackage{graphicx}

\if@usehyper
\RequirePackage[colorlinks=false,allbordercolors={1 1 1}]{hyperref}
\fi

\if@abbrvbib
\else
\fi

\bibpunct{(}{)}{;}{a}{,}{,}

\newcommand{\Diffo}{\operatorname{Diff}_0(M)}
\newcommand{\Diff}{\operatorname{Diff}(M)}
\newcommand{\id}{\text{id}}
\newcommand{\R}{\mathbb{R}}
\newcommand{\PS}{(\Omega , \mathcal{F} , \mathbb{P})}
\newcommand{\eqdef}{\ensuremath{\stackrel{\mbox{\upshape\tiny def.}}{=}}}

\newtheorem{lemma}{Lemma}[section]
\newtheorem{theorem}{Theorem}[section]
\newtheorem{example}{Example}[section]

\title{Learning Random Diffeomorphisms and stochastic flow of diffeomorphisms on Compact Manifolds}
\author{%
     Hossein Rouhvarzi \\
	\texttt rouhvarzih@gmail.com\\
     McMaster University and the Vector Institute\\
	Department of Mathematics}
\date{}

\begin{document}

\maketitle

\begin{abstract}
    We show how to learn stochastic flow of diffeomorphisms on connected paracompact $C^\infty$ manifold constructively, furthermore if the manifold is compact, we show one can theoretically learn any random diffeomorphisms in the identity component of the Compact Smooth Manifold. 
\end{abstract}

\section{Introduction:}

Stochastic flow of diffeomorphisms has been studied majorly by Hiroshi Kunita and Shinzo Watanabe~\cite{Kunita1984SDEandSFD,LEJAN1984307}. Though there has been studies on learning random flows~\cite{mccallum2026strongstochasticflowmaps,NEURIPS2025_18abbeef,pan2026itomapsanystepsdes} it is only limited to brownian flows. In this article we try to learn the general random maps of stochastic flow of diffeomorphisms with enough regularities but on a more restricted space, namely on connected paracompact $C^\infty$ manifolds. We further show by limiting the manifold more to only compact case, one can also learn random diffeomorphims in the identity group of the compact manifold. The result for the random diffeomrphisms in the identity component is a theoretic result as one might not be able to find the selection theorem explicitly, but other than that everything can be constructed. This means having assumptions for the stochastic flow of diffeomorphisms, one can learn the flow. 

As a motivation, one can refer to computational anatomy or generative models in deep learning. 
One might consider stochastic LDDMM models, which add randomness to the
deformation flow\footnote{This is because observed shapes or images of shapes exhibit variations due to multiple factors, such as inter-subject anatomical differences, disease-specific effects, and measurement noise. In addition, neurodegenerative diseases such as Alzheimer’s disease can cause temporal shape changes as the disease progresses. Finally, image acquisition and processing algorithms for extracting shape information can cause measurement variation in the estimated shapes \cite{arnaudon2016stochasticlargedeformationmodel},\cite{arnaudon2019geometric}.}. For example consider the symmetric SDE
\[
d\phi_t(x)
=
v_t\bigl(\phi_t(x)\bigr)\,dt
+
\sum_{k=1}^{m}
\sigma_k\bigl(\phi_t(x)\bigr) \circ dW_t^k,
\quad
\phi(x) = x.
\]
If the coefficients are $C^{\infty,1}_b$ functions~\cite[Theorem 3.7.1]{kunita2019flows}, the solution is a stochastic flow of diffeomorphisms. 
The same regularity on the reverse diffusion process in Denoising Diffusion Probabilistic Models (DDPMs)~\citet{Ho2020DDPM,tang2025score,song2021score,TimeRevSDE1986Pardoux,ANDERSON1982ReverseTime}
    \begin{equation}
    \label{eq:FokerPlunkReverseDDPM}
        dX \eqdef \left( f(t,X)- \frac{1}{2}g^2(t) \nabla_X \log p_t(X) \right) dt + g(t) d\bar W,\footnotemark
    \end{equation}
    \footnotetext{
    where $\bar W$ is a standard brownian motion and $f: \R^{D+1} \rightarrow \R^D$, $g:\R \rightarrow \R$ are pre-assigned~\citet{lai2023fpdiffusionimprovingscorebaseddiffusion} and $\nabla_x \log p_t(x)$ is the score function~\citep{Luo2022UndeDiffM};~\citet{song2019generative}
    }
also results the same stochastic flow of diffeomorphisms. Another randomness can come from the input, for example in flow matching the resulted diffeomorphism coming from the time-one flow of the vector field $V_\theta$ ~\citet{lipman2023flowmatchinggenerativemodeling} for normalizing flows~\citep{lu2026generativemodelsprinciplesarchitectures};~\citet{Danilo2015NF} takes a random variable as an input, resulting a random diffeomorphism. 
\section{Preliminaries}
\subsection{About spaces $\Diff$ and $C^r\bigl([0,1],\Diffo \bigr)$}
Consider probability space $\PS$ and smooth compact Riemannian manifold $(M,g)$. Note that as $M$ is compact, it is geodesically complete \cite[Corollary  6.22]{Lee2018RiemannianManifolds} and is a diffeomorphism on sufficiently small enough neighborhoods \cite[Lemma 6.16]{Lee2018RiemannianManifolds} . Regard the topology of $\Diff$ and $C^r\bigl([0,1],\Diffo \bigr)$ to be the compact-open $C^\infty$ and $C^1C^\infty$ (uniformly $C^\infty$ with respect to time).

The charts of the infinite dimensional manifold of $\Diff$ is constructed from the exponential map of the compact finite dimensional manifold $M$. In particular, for every $g$ in a sufficiently small enough open neighborhood $U_f$ of $f$, define the vector field $X^g$ of $M$ as:
\begin{equation}
    X^g(x) \eqdef \exp^{-1}_{f(x)} (g(x)).
\end{equation}
This gives an open neighborhood of the separable Fréchet space\footnote{with semi-norms $p_k(X) = \sup_{x \in M} \|\nabla^k X(x)\|_g$ for the Levi-Civita connection} $\mathfrak{X}(M)$.
Thus, $$\{(U_f, \exp^{-1}_{f}): U \text{ open around } f \in \Diff \}$$ is an atlas for the infinite dimensional manifold $\Diff$. One can also deduce the same by the fact that $\Diff$ is an open subset of the separable Fréchet manifold $C^\infty(M,M)$~\cite[corollary 2.8]{Schmeding_2022}.  
Note that this means tangent vectors at a point $f \in \Diff$ are the smooth vector fields $X^g \in \mathfrak{X}(M)$ for any $g \in U_f$.
Now for any $\xi \in \Diffo$ and small enough open neighborhood $U_\xi \subset \Diff$ around $\xi$, one can find an isotopy to any diffeomorphism $\eta \in U_\xi$ using the Riemannian exponential map. As $\mathfrak{X}(M)$ is locally convex, the isotopy $F(t,\cdot) \eqdef (tX^\xi + (1-t)X^\eta)$ lies inside the same open neighborhood of $X^\xi$, then $\exp^{-1}(F)$ is the desired isotopy. Concatenating this two isotopy with the isotopy from the identity to $\xi$, one deduces that $\Diffo$ is an open subset of the separable Fréchet manifold $\Diff$, showing that $\Diffo$ is also a separable Fréchet manifold. One can repeat the same argument uniformly in time for $C^r\bigl([0,1],\Diffo \bigr)$ and the space of time dependent vector fields on $M$. So $C^r\bigl([0,1],\Diffo \bigr)$ is a Polish space (in particular a separable Fréchet manifold).

\subsection{Notation}
\begin{itemize}
    \item $\Diff$ is the group of diffeomrophisms and we show the identity group by $\Diffo$.
    \item Let $C^\infty\bigl([0,1],\Diffo \bigr)$ be the smooth path space in the identity group.\footnote{There exists such path for any $f\in \Diffo$. By definition there exists an isotopy, consider small time intervals, by using exponential function at identity one can construct piecewise smooth path, with reparameterization it becomes smooth.}
    \item 
        Let $\alpha=(\alpha_1,\ldots,\alpha_d)$ be a multi-index of non-negative integers and
        $|\alpha|=\alpha_1+\cdots+\alpha_d$. Set
        \[
        D^\alpha f
        =
        D_1^{\alpha_1}\cdots D_d^{\alpha_d}f
        =
        \frac{\partial^{|\alpha|}f}
        {(\partial x^1)^{\alpha_1}\cdots(\partial x^d)^{\alpha_d}}.
        \]
        
        Let $m,N$ be non-negative integers, $0\leq \delta \leq 1$, and $p\geq 1$.
        Let $K$ be a compact subset of a domain $\mathbb{D}\subset \mathbb{R}^d$ and
        \[
        B_N=\{x\in \mathbb{R}^d: |x|\leq N\}.
        \]
    \item 
        Let
        \[
        C^{m,\delta}
        \eqdef
        \{f\in C^m:\|f\|_{m+\delta;K}<\infty
        \text{ for any compact subset } K\subset \mathbb{D}\},
        \]
        Where:
        \[
        \|f\|_{m;K}
        \eqdef
        \sup_{x\in K}\frac{|f(x)|}{1+|x|}
        +
        \sum_{1\leq |\alpha|\leq m}\sup_{x\in K}|D^\alpha f(x)|,
        \]
        and:
        \[
        \|f\|_{m+\delta;K}
        \eqdef
        \|f\|_{m;K}
        +
        \sum_{|\alpha|=m}
        \sup_{\substack{x,y\in K\\ x\neq y}}
        \frac{|D^\alpha f(x)-D^\alpha f(y)|}{|x-y|^\delta},
        \]
    \item 
        The local characteristic 
        \[
        (a(x,y,t),\,b(x,t),\,A_t).
        \]
        is in the class $B^{m,\delta}$ if
        \[
        \int_0^T \|a(t)\|^{\sim}_{m+\delta;K}\,dA_t<\infty
        \quad\text{and}\quad
        \int_0^T \|b(t)\|_{m+\delta;K}\,dA_t<\infty
        \quad\text{a.s.}
        \]
        for any compact subset $K\subset \mathbb{D}$.
        where:
        \[
        \|g\|^{\sim}_{m;K}
        \eqdef
        \sup_{x,y\in K}
        \frac{|g(x,y)|}{(1+|x|)(1+|y|)}
        +
        \sum_{1\leq |\alpha|\leq m}
        \sup_{x,y\in K}
        |D_x^\alpha D_y^\alpha g(x,y)|,
        \]
        \[
        \|g\|^{\sim}_{\delta;K}
        \eqdef
        \sup_{\substack{x,x',y,y'\in K\\ x\neq x',\, y\neq y'}}
        \frac{
        |g(x,y)-g(x',y)-g(x,y')+g(x',y')|
        }
        {|x-x'|^\delta |y-y'|^\delta},
        \]
        \[
        \|g\|^{\sim}_{m+\delta;K}
        \eqdef
        \|g\|^{\sim}_{m;K}
        +
        \sum_{|\alpha|=m}
        \|D_x^\alpha D_y^\alpha g\|^{\sim}_{\delta;K}.
        \]
    \item $\phi_{s,t}$ is called a stochastic flow of measurable maps if
        \begin{enumerate}[(i)]
        \item $\phi_{s,t}(x,\cdot)$ is continuous in probability w.r.t. $(s,t,x)$,
        \item $\phi_{s,s} = \mathrm{identity\ map}$ a.s. for each $s$,
        \item $\phi_{s,u} = \phi_{t,u} \circ \phi_{s,t}$ a.s. for each $s < t < u$.
\end{enumerate}
    Furthermore, if for each $s<t$, $\phi_{s,t}$ is a diffeomorphism, it is called stochastic flow of diffeomorphisms.
    \item $X(x,t)$ is called a $C$-valued martingale if it is an
        $\mathbb{R}^d$-valued martingale for each $x$. It is called a
        $C^k$-valued martingale if $D_x^\alpha X(x,t)$ is a $C$-valued
        martingale for any $|\alpha| \leq k$.
        
    \item Let $X(x,t)$ be a continuous random field which admits the following
        decomposition:
        \[
            X(x,t) = X(x,0) + Y(x,t) + V(x,t),
        \]
        where $Y(x,t)$ is a $C$-valued martingale, $V(x,t)$ an increasing process and
        \[
            Y(x,0)=0, \qquad V(x,0)=0.
        \]
        Then $X(x,t)$ is called a $C$-semimartingale.
        
        If $Y(x,t)$ is a $C^k$-martingale and
        $D_x^\alpha V(x,t)$, $|\alpha| \leq k$, is of bounded variation, then
        it is called a $C^k$-semimartingale.
\end{itemize}

\section{Main result}
\begin{theorem}[Learning an orientation preserving random diffeomorphism]
\label{main_theorem}
    For any orientation preserving random diffeomorphism $F$ which is a measurable function $F : \PS \rightarrow \Diffo$, there exists a neural random flow of diffeomorphisms $\phi^\theta_{0,t}(x) \in  C^r\bigl([0,1],\Diffo\bigr)$ for $r\geq 1$ such that 
    \[
    \phi^\theta_{0,1}(x,\omega) = F(\omega)(x)
    \]
\end{theorem}
We will prove the above theorem with more details about the learning method and neural random flow at the end of this section. First we need to prove two main theorems.

\subsection{Random diffeomorphism to random flow}

\begin{theorem}
Any orientation preserving random diffeomorphism $F$ which is a measurable function $F : \PS \rightarrow \Diffo$, can be considered as the time-one of a stochastic flow of diffeomorphism $\phi_{0,t}(x) \in  C^r\bigl([0,1],\Diffo\bigr)$ for $r\geq 1$.
\end{theorem}
\begin{proof}
Considering the end point map 
\[
e_1 : C^r\bigl([0,1],\Diffo \bigr)
\longrightarrow \Diffo,
\qquad
e_1(\phi_\cdot) \eqdef \phi_1 .
\]
It is easy to check that with $C^rC^\infty$ topology, $e_1$ is continuous and open. Define the multifunction $\psi : \Diffo \rightarrow C^r\bigl([0,1],\Diffo \bigr)$ as 
\[
\psi(f) \eqdef \{\phi_\cdot \in C^r\bigl([0,1],\Diffo \bigr) : \phi_0=\id, \; \phi_1=f\}.
\]
Define the closed subset:
\[
P \eqdef \{\phi \in C^r([0,1], \Diffo) : \phi_0 = \id\}.
\]
One can write:
\[
\psi(f) = \{\phi \in P : \phi_1 = f\} = e_1^{-1}(\{f\}) \cap P.
\]
$\psi(f)$ is closed and nonempty (as $f \in \Diffo$); also to show $\psi$ is weakly measurable one must prove for any open $U \subset C^r\bigl([0,1],\Diffo)$:
\[
\{f \in \mathrm{Diff}_0(M) : \psi(f) \cap U \neq \varnothing\}
\]
is Borel in $\Diffo$ but  
\[
\begin{aligned}
\{f:\psi(f)\cap U\neq\varnothing\}
&=\{f:e_1^{-1}(\{f\})\cap P\cap U\neq\varnothing\}\\
&=\{f:\exists \gamma\in P\cap U,\ \gamma(1)=f\}\\
&=e_1(P\cap U).
\end{aligned}
\]
This shows Borel measurability in the path space. It does not establish that
\[
\{f:\psi(f)\cap U\neq\varnothing\}
\]
is Borel in \(\operatorname{Diff}_0(M)\).
To show this, take \(\gamma\in U\cap P\) and let \(f=\gamma(1)\). Choose a chart \(\varphi\) around \(\mathrm{id}\) with \(\varphi(\mathrm{id})=0\) and convex image.
For \(g\) sufficiently close to \(f\), define
\[
\gamma_g(t)=
\varphi^{-1}\left(t\varphi(g\circ f^{-1})\right)
\circ\gamma(t).
\]
Then
\[
\gamma_g(0)=\mathrm{id},\qquad
\gamma_g(1)=g,
\]
and, by smoothness of the group operations,
\[
\gamma_g\xrightarrow[g\to f]{C^r}\gamma.
\]
Since \(U\) is open, \(\gamma_g\in U\cap P\) for every \(g\) sufficiently close to \(f\). Consequently, \(e_1(U\cap P)\) is open.
which means $\psi$ is weak measurable.
Then by \cite[Theorem A]{Tu1977MeasurableSelcetion} one can find a selection (a measurable function) $s : \Diffo \rightarrow C^r\bigl([0,1],\Diffo\bigr)$ for the function $\psi$. 

For the orientation preserving random diffeomorphism $F$, one can consider it as the end point of a random path as follows: 
\begin{equation}
\label{Def:Flow_Main}
    \phi^\omega_t(x) \eqdef s(F(\omega))(t,x)  \Longrightarrow \phi^\omega_0(\cdot) = \id_M, \quad \phi^\omega_1(\cdot) = F(\cdot,\omega),
\end{equation}
which is a measurable function in $\omega$. 
Recall for a function $\phi \in C^r\bigl([0,1],\Diffo\bigr)$ the derivative function with respect to time $t$ lies in $\Gamma^{r,\infty}(\phi_{t}^*TM)$.
As $r\geq 1$; this results the vector field 
\[
v_t^\omega(x)
=
\partial_t \phi^\omega_t\bigl((\phi^\omega_t)^{-1}(x)\bigr), \qquad
v: [0,1] \times M \times \Omega \rightarrow TM, \qquad 
v_t^\omega (x) \in T_xM
\]
Extending $v$ smoothly to an open set $J \supset [0,1] $,  as $M$ is smooth, if we consider for $\forall s \in J$ the system
\begin{equation}
    \dot{\phi}_{s,t}(x) := \frac{d\phi_{s,t}(x)}{dt}
= v\bigl(\phi_{s,t}(x)(\cdot),t,\omega\bigr),
\qquad
\phi_{s,s}(x) = x,
\end{equation}
has unique path-wise maximal integral curve (solution) by \cite[Theorem 9.48]{LeeSmoothManifolds} on its open domain $\mathcal{E}^{(s,p)}=\{\,t\in J :(t,s,p)\in\mathcal{E}\,\}$ containing $s$,
where $\mathcal{E} \subseteq J \times J \times M$ and satisfying the usual additive group property.
\\
In particular,the solution of the RODE:
\begin{equation}
\label{RDE_Main}
\dot{\phi}_{0,t}(x) := \frac{d\phi_{0,t}(x)}{dt}
= v\bigl(\phi_{0,t}(x)(\cdot),t,\omega\bigr),
\qquad
\phi_{0,0}(x) = x,
\end{equation}
is indistinguishable with $\phi_\cdot$ in~\eqref{Def:Flow_Main} on $[0,1]$ by construction. Note the time one flow of this RODE is the random diffeomorphism $F(\omega)$. Let $d$ be the distance metric induced by $g$.
As $\phi_{s,t}$ is continuous
\begin{equation}
    \mathbb{P} \left(d( \phi_{s_n,t_n}(x_n) , \phi_{s,t}(x) ) > \epsilon \right) \rightarrow 0
\end{equation}
as $(s_n,t_n) \rightarrow (s, t)$, Which shows that $\phi_{s,t}$ is a stochastic flow of diffeomorphisms. 
\end{proof}

\subsection{Learning the stochastic flow of diffeomorphism}
The results of this section also works for the more general case "paracompact" manifolds.
\begin{lemma}
Let $\phi_{s,t}$ be a forward $C^{k,\delta}$-semimartingale flow
such that for every $s$ the local characteristic of
$f(\phi_{s,t}(x))$ belongs to the class $B^{k,\delta}$ for any
$f \in C^\infty(M)$ where $k \geq 2$ and $\delta > 0$.
Then there exists a unique forward random infinitesimal generator
$F(t)$ of $\phi_{s,t}$ (in the sense of the Stratonovich integral)
with values in $\mathfrak{X}^{k-1}(M)$ with local characteristic
belonging to the class $(B^{k,\delta}, B^{k-1,\delta})$.
\begin{equation}
\label{eq:Forward_stra}
    f(\phi_{s,t}(x)) - f(x)
=
\int_s^t F(\circ dr)\, f(\phi_{s,r}(x)).
\end{equation}
As Itô integral one can write 
\begin{equation}
\label{eq:backward_stra}
\begin{split}
        f(\phi_{t,s}(x)) - f(x)
    & =
    \int_s^t F(\circ \hat{d}r)\, f(\phi_{t,r}(x)) \\
    & =
    \int_s^t F(\hat{d}r)\, f(\phi_{t,r}(x))
    +
    \int_s^t L_r^0 f(\phi_{t,r}(x))\, \hat{d}A_r .
\end{split}
\end{equation}
where
\[
F(t)f \eqdef \int _0^t X_s(dr)f(\phi^{-1}_{s,r}),
\qquad
X_s(t)f(x) \eqdef f(\phi_{s,r}) - f(x).
\]
and
\begin{equation}
\label{eq_OperatorLt0}
L_t^0 f(x)
=
\frac12\sum_{i,j}a^{ij}(x,x,t)
\frac{\partial^2 f}{\partial x^i\partial x^j}(x)
+
\sum_i c^i(x,t)
\frac{\partial f}{\partial x^i}(x),
\qquad
c^i(x,t)
=
\frac12\sum_{j=1}^{d}
\left.
\frac{\partial a^{ij}(x,y,t)}{\partial x^j}
\right|_{y=x}
\end{equation}
\end{lemma}
\begin{proof}
    For the proof refer to~\cite[Theorem 4.8.8]{kunita1990stochastic}
\end{proof}
As $F$ is a semi-martingale it means $F(t) f = M(t)f + I(t)f$ 
where 
\[
 M(t)f \eqdef \sum_i M^i(x,t)  \frac{\partial f}{\partial x^i}
 ,
 \qquad
 I(t)f \eqdef \sum_i I^i(x,t)  \frac{\partial f}{\partial x^i}.
\]
For a coordinate neighborhood $\eta = (x^1, \dots, x^d)$
consider $F^i(x,t) = F(t)x^i$, $i=1,\dots,d$ then $F^i(x,t)$ are continuous semimartingales.
Write $F^i(x,t) = M^i(x,t) + I^i(x,t)$ with respect to the martingale and increasing process parts $M^i(t), I^i(t)$. Moreover, consider an adapted neural network
\[
\phi^\theta_{s,t}(x)
=
\mathcal N_\theta(s,t,x,\mathcal H_t),
\]
where \(\mathcal H_t\) contains the available driving noise and coefficient information up to time \(t\).
\begin{theorem} 
Assuming the assumptions of the last lemma, if further $I^i$ is of bounded variation,
$
I^i \in BV([0,1];\Gamma^0(T\mathcal M)),
$
then
there exists a constructable increasing process $A_t$ constructed from $M,I$ such that for 
\begin{equation}
\begin{aligned}
a^{i,j}(x,y,t)=
\frac{d\langle M^i(x),M^j(y)\rangle_t}{dA_t},
\qquad
b^i(x,t)=\frac{dI^i(x,t)}{dA_t},
\end{aligned}
\end{equation}
the residual
\[
\begin{aligned}
R_\theta(s,t,x)
={}\phi^\theta_{s,t}(x)-x
-\int_s^t M(\phi^\theta_{s,r}(x),dr)
-\int_s^t \beta_r(\phi^\theta_{s,r}(x))\,dA_r.
\end{aligned}
\]
learns the stochastic flow $\varphi_{s,t}$ by minimizing the loss
\[
\mathcal L(\theta)
=
\mathbb E_{s,t,x,\omega}
\left[
\left\|R_\theta(s,t,x)\right\|^2
\right].
\]
where 
$\beta_r = b_r+c_r$ , 
\[
c^i(x,t)
=
\frac12\sum_{j=1}^{d}
\left.
\frac{\partial a^{ij}(x,y,t)}{\partial x^j}
\right|_{y=x}.
\]
\end{theorem}

\begin{proof}
Choose a countable dense subset
\(
\{x_1,x_2,\ldots\}\subseteq\mathcal M.
\)
At each \(x_n\), define the scalar quadratic variation
\[
Q_n(t)=\sum_{j=1}^d
\langle M^j(x_n)\rangle_t,
\]
where the components are taken in an orthonormal frame at \(x_n\).
Now define
\begin{equation}
\label{AtMQn}
    A_t^M
=
\sum_{n=1}^{\infty}
2^{-n}\frac{Q_n(t)}{1+Q_n(t)}.
\end{equation}
Since
\[
d A_t^M
=
\sum_{n=1}^{\infty}
\frac{2^{-n}}{(1+Q_n(t))^2}\,dQ_n(t),
\]
we immediately obtain
\[
d\langle M^j(x_n)\rangle_t
\ll d A_t^M.
\]
For an arbitrary \(x\in\mathcal M\), choose \(x_{n_k}\to x\). Joint continuity implies, in a common local frame,
\[
\sup_{t\in[0,1]}
|M^j(x_{n_k},t)-M^j(x,t)|
\xrightarrow{\mathbb P}0.
\]
For continuous local martingales, this implies convergence of the quadratic variation of the difference to zero in probability. 
Consequently, using a subsequence and the Kunita–Watanabe inequality~\cite[Theorem 3.8]{ZHANG20115774}, we obtain for each fixed \(x,y\),
\[
d\langle M^i(x),M^j(y)\rangle_t
\ll d A_t^M
\quad\text{a.s.}
\]
define
\[
A_t^{B,i}=
\sup_{\pi}
\sum_{i=0}^{N-1}
\sup_{x\in\mathcal M}
|I^i(x,t_{i+1})-I^i(x,t_i)|_g,
\]
where the supremum is taken over all partitions
$\pi=\{0=t_0<\cdots<t_N=t\}.$
This is the total variation of \(I^i\) in the Banach space \(\Gamma^0(T\mathcal M)\).
For every \(x\in\mathcal M\) and \(s<t\),
\[
|I^i(x,t)-I^i(x,s)|_g
\leq A_t^{B,i}-A_s^{B,i}.
\]
Consequently,
\[
dI^i(x,t) \ll dA_t^{B,i}
\qquad\forall x\in\mathcal M.
\]
Considering the sum 
\[
A_t^B=\sum_{i=1}^d A_t^{B,i}.
\]
and combining the two 
\begin{equation}
\label{eq_IncreasingPart}
    A_t=A_t^M+A_t^B.    
\end{equation}
Then both desired absolute continuity properties hold, and the Radon–Nikodym theorem gives
\begin{equation}
\label{eq_CharacteristicsofF}
\begin{aligned}
a^{i,j}(x,y,t)&=
\frac{d\langle M^i(x),M^j(y)\rangle_t}{dA_t},\\[4pt]
b^i(x,t)&=\frac{dI^i(x,t)}{dA_t}.
\end{aligned}
\end{equation}
which $(a^{i,j},b^i , A_t)$ is known as the local characteristic of $F$.
This enables us to calculate the operator in~\eqref{eq_OperatorLt0}.
One can take $f(x) = x^i$ so
\[
\frac{\partial f}{\partial y^j}=\delta_{ij},
\qquad
\frac{\partial^2f}{\partial y^j\partial y^k}=0.
\]
rewriting~\eqref{eq:backward_stra}
\[
\begin{aligned}
\phi^i_{s,t}(x)
={}&x^i+\int_s^t M^i(\phi_{s,r}(x),dr) + \int_s^t (b_r^i+c_r^i)(\phi_{s,r}(x))\,dA_r.
\end{aligned}
\]
where $\beta^i_r = b_r^i+c_r^i$ and $A_t$ is the 
continuous strictly increasing process defined in~\eqref{eq_IncreasingPart} commonly for every $f$. Then the result is obvious.
\end{proof}

\begin{example}
Take the translation flow \(\phi_{s,t}(x)=x+W_t-W_s\). With \(A_{1,t}=t\), the correction is \(L^{0,(1)}f=\tfrac12 f''\). In the construction, every \(Q_n(t)=t\) and \(I=0\), so
\[
A_{2,t}=\frac{t}{1+t},\qquad
dA_{2,t}=\frac{dt}{(1+t)^2},\qquad
L^{0,(2)}_t f=\frac{(1+t)^2}{2}f''.
\]
This calculation gives a different pointwise operator, but it gives exactly the required correction in the flow equation:
\[
(L^{0,(2)}_t f)\,dA_{2,t}=\tfrac12 f''\,dt.
\]
\end{example}

\subsection{NN architecture}

The neural network can be an RNN but for it to be a diffeomorphism, one should use neural ODEs. For example suppose initially that \(\mathcal M=\mathbb R^d\) and that the martingale field admits the representation
\[
M(x,t)=\sum_{j=1}^m\int_0^t
\sigma_j(x,r)\,dW_r^j.
\]
where \(W^1,\ldots,W^m\) are independent standard Brownian motions, \(\sigma_j(\cdot,r)\) are (predictable) vector fields on \(\mathcal M\) and \(m\) is the number of independent sources of noise.
It's worth noting that such representation gives a finite-dimensional factorization of the covariance kernel
\[
a_r^{i\ell}(x,y)\,dA_r
=
\sum_{j=1}^m
\sigma_j^i(x,r)\sigma_j^\ell(y,r)\,dr.
\]
Now consider \(m+1\) neural networks
\[
V_\theta^j:\mathbb R^d\times[0,1]\longrightarrow\mathbb R^d,
\qquad j=0,\ldots,m.
\]
Each of these can be an ordinary MLP with smooth activation functions such as \(\tanh\).

For each interval \([t_k,t_{k+1}]\), solve the following ordinary differential equation in an auxiliary time variable \(u\in[0,1]\):
\[
\begin{aligned}
\frac{dz_u}{du}
&=
V_\theta^0(z_u,t_k)\Delta t_k
+
\sum_{j=1}^m
V_\theta^j(z_u,t_k)\Delta W_k^j,\\
z_0&=x.
\end{aligned}
\]
Here,
\[
\Delta W_k^j=W_{t_{k+1}}^j-W_{t_k}^j.
\]
For each fixed realization \(\omega\), the increments are simply real numbers. Consequently, one solves a deterministic ODE for that realization.
Define
\[
\Psi_k^\theta(x,\omega):=z_1.
\]
The approximated stochastic flow is then
\[
\phi^\theta_{t_0,t_n}
=
\Psi^\theta_{n-1}\circ\cdots\circ\Psi^\theta_0.
\]
In fact, each \(\Psi_k^\theta\) is the time-one flow of an autonomous random vector field. (cf. the deterministic case~\cite{rouhvarzi2026autonomousflowbasedgeneration}
\subsection{Computing loss}
Let
\[
 A_t^{M,N}
=
\sum_{n=1}^{N}
2^{-n}\frac{Q_n(t)}{1+Q_n(t)}.
\]
as in~\eqref{AtMQn} with deterministic uniform approximation bound
\[
\begin{aligned}
\sup_{t\in[0,1]}
| A_t^M- A_t^{M,N}|
\leq \sum_{n=N+1}^{\infty}2^{-n} =2^{-N}.
\end{aligned}
\]
Therefore,
\(
N\geq\left\lceil\log_2\frac1\varepsilon\right\rceil
\)
guarantees an approximation error of at most \(\varepsilon\).
Consider a partition
\[
s=t_0<t_1<\cdots<t_N=t.
\]
Define
\[
\Delta M_k(y)=M(y,t_{k+1})-M(y,t_k),
\qquad
\Delta A_k=A_{t_{k+1}}-A_{t_k},
\]
and write
\[
Y_k^\theta=\phi^\theta_{s,t_k}(x).
\]
Using the left-endpoint approximation of the Itô integral, one can train with the following loss, enforcing \(Y_0^\theta=x\):
\[
\begin{aligned}
\mathcal L_N(\theta)
=\mathbb E\Bigg[
\sum_{k=0}^{N-1}
\Big\|
Y_{k+1}^\theta-Y_k^\theta
-\Delta M_k(Y_k^\theta)
-\beta_{t_k}(Y_k^\theta)\Delta A_k
\Big\|^2
\Bigg].
\end{aligned}
\]
\subsection{Proof of Theorem~\ref{main_theorem}}
Considering Last sections, we are ready to prove the main theorem.
\begin{proof}
    By Theorem 3.2. one can consider $F$ as the end point of a stochastic flow of diffeomorphism in $C^r\bigl([0,1],\Diffo\bigr)$. This space is rich enough that satisfies the regularity assumptions of Theorem 3.3., so one can learn the random diffeomorphisms on compact manifolds. 
    In particular 
    For every \(f\in C^\infty(M)\) and fixed \(s\), define
\[
\varphi_{s,t}=\phi_t\circ\phi_s^{-1}.
\]
for
\[
\phi\in C^r\bigl([0,1],\operatorname{Diff}^{\infty}(M)\bigr)
\quad
\]
By smoothness of composition,
\[
t\longmapsto f\circ\varphi_{s,t}
\in C^r([s,1],C^\infty(M)).
\]
Consequently,
\[
b^{f,s}_t:=\partial_t(f\circ\varphi_{s,t})
\in C^{r-1}([s,1],C^\infty(M)).
\]
Hence, for every compact coordinate subset \(K\), every \(k\in\mathbb N\) and \(0<\delta\leq1\),
\[
\begin{aligned}
\int_s^1\|b^{f,s}_t\|_{C^{k,\delta}(K)}\,dt
&\leq (1-s)
\sup_{t\in[s,1]}
\|b^{f,s}_t\|_{C^{k,\delta}(K)}\\
&<\infty
\qquad\text{a.s.}
\end{aligned}
\]
As they are adapted, one therefore obtains
\[
(a^{f,s},b^{f,s},A_t)
=
\left(0,\partial_t(f\circ\varphi_{s,t}),t\right)
\in B^{k,\delta}.
\]
for every finite \(k\).
\end{proof}

\section{Acknowledgment}
I acknowledgment Omni and Ontario Council of University Libraries for providing valuable books on stochastic flows and stochastic calculus. 

\bibliography{references}

\end{document}